\documentclass[pdflatex,sn-basic]{sn-jnl}

\usepackage[T1]{fontenc}
\usepackage[utf8]{inputenc}
\usepackage{graphicx}
\usepackage{amsmath,amssymb,amsfonts}
\usepackage{booktabs}
\usepackage{xcolor}
\usepackage{textcomp}
\usepackage{url}

\definecolor{revisionred}{RGB}{0,0,0}
\definecolor{black}{RGB}{0,0,0}
\newcommand{\rev}[1]{{\color{black}#1}}

\theoremstyle{thmstyleone}

\DeclareUnicodeCharacter{00D7}{\ensuremath{\times}}
\DeclareUnicodeCharacter{2212}{\ensuremath{-}}
\DeclareUnicodeCharacter{2264}{\ensuremath{\leq}}
\DeclareUnicodeCharacter{2265}{\ensuremath{\geq}}
\DeclareUnicodeCharacter{0394}{\ensuremath{\Delta}}
\DeclareUnicodeCharacter{03B1}{\ensuremath{\alpha}}
\DeclareUnicodeCharacter{03BB}{\ensuremath{\lambda}}
\DeclareUnicodeCharacter{03B8}{\ensuremath{\theta}}
\DeclareUnicodeCharacter{03B2}{\ensuremath{\beta}}
\DeclareUnicodeCharacter{03BC}{\ensuremath{\mu}}
\DeclareUnicodeCharacter{03C3}{\ensuremath{\sigma}}
\DeclareUnicodeCharacter{03C0}{\ensuremath{\pi}}
\DeclareUnicodeCharacter{221E}{\ensuremath{\infty}}

\begin{document}

\title{Scalable joint learning of shared and state-specific directed networks from multi-state count data}

\author[1]{\fnm{Noriaki} \sur{Sato}}\email{noriakis@ims.u-tokyo.ac.jp}
\author[2]{\fnm{Marco} \sur{Scutari}}\email{scutari@bnlearn.com}
\author[3]{\fnm{Shuichi} \sur{Kawano}}\email{skawano@math.kyushu-u.ac.jp}
\author[4,5]{\fnm{Rui} \sur{Yamaguchi}}\email{r.yamaguchi@aichi-cc.jp}
\author*[1]{\fnm{Seiya} \sur{Imoto}}\email{imoto@hgc.jp}

\affil[1]{\orgdiv{Division of Health Medical Intelligence, Human Genome Center}, \orgname{the Institute of Medical Science, the University of Tokyo}, \orgaddress{\city{Minato-ku}, \state{Tokyo}, \country{Japan}}}
\affil[2]{\orgname{Istituto Dalle Molle di Studi sull'Intelligenza Artificiale (IDSIA)}, \orgaddress{\city{Lugano}, \country{Switzerland}}}
\affil[3]{\orgdiv{Faculty of Mathematics}, \orgname{Kyushu University}, \orgaddress{\city{Fukuoka}, \country{Japan}}}
\affil[4]{\orgdiv{Division of Cancer System Biology}, \orgname{Aichi Cancer Center Research Institute}, \orgaddress{\city{Nagoya}, \country{Japan}}}
\affil[5]{\orgdiv{Division of Cancer Informatics}, \orgname{Nagoya University Graduate School of Medicine}, \orgaddress{\city{Nagoya}, \country{Japan}}}

\abstract{Learning directed graphs from related count datasets requires sharing information while allowing their structures to differ. We propose a method that jointly estimates state-specific directed acyclic graphs using a negative-binomial likelihood, sparsity penalties, and a differentiable acyclicity function. A reference-anchored formulation estimates coefficient differences from a designated reference graph, whereas a latent-backbone formulation estimates a shared component without choosing a reference. We characterize how the shared and deviation penalties allocate fixed state coefficients between these components. Simulations evaluate reference, state-specific, and differential-edge recovery across variable network sizes and compare accuracy--runtime trade-offs with causal-structure and multi-graph learning baselines. The results suggest that structured joint estimation can recover heterogeneous directed networks while retaining state-specific differential network structures. We also describe a subsampling-based procedure for penalty selection and bootstrap filtering for binary graph reporting.}

\keywords{network structure learning, directed acyclic graphs, count data, stability selection, graphical models}

\maketitle

\section{Introduction}\label{sec:introduction}


Learning directed networks from several related datasets is a structured multi-state learning problem. Estimating one graph per state discards cross-state information, whereas pooling all observations or fixing a common topology suppresses structural heterogeneity. The problem is especially difficult for sparse, overdispersed counts, where graph estimation, state comparison, and computational scaling must be handled simultaneously.

Here, we develop a joint learning framework in which each state-specific directed acyclic graph (DAG) is represented by a cross-state component and a sparse deviation. A latent-backbone formulation learns a reference-free shared component, while a reference-anchored formulation estimates changes from a specified control. Both are trained with a negative-binomial scoring function, structured sparsity, and differentiable acyclicity constraints. 

Our contributions are:
\begin{itemize}
\item a joint learning objective for count-valued data that estimates state-specific DAGs using either a reference-anchored or a latent-backbone decomposition;
\item an edge-wise characterization of how the shared and deviation penalties determine the latent-backbone allocation when the effective state coefficients are fixed; and
\item an evaluation of graph recovery and runtime in simulations.
\end{itemize}
We also describe subsampling-based penalty selection and bootstrap filtering for reporting binary graphs.


The remainder of the paper first positions the method relative to multi-condition graphical modeling and network structure learning. We then define the learning problem and objectives, describe model selection and bootstrap-based consensus analysis, and present the experimental protocol and results.

\section{Related work}\label{sec:related-work}

\subsection{Differential and multi-state graph learning}
A related line of research concerns context-specific independence in Bayesian networks, which represents conditional independences, or local changes in dependence structure, that hold only under particular assignments of context variables \citep{boutilier1996csi}, but it does not directly estimate a collection of shared and differential DAGs. Difference causal inference (DCI) targets a sparse difference causal graph between two linear-Gaussian models, identifying edges that appear, disappear, or change weights \citep{belyaeva2021dci}. BayesDAG0 performs Bayesian differential DAG learning for two zero-inflated count datasets using parallel-tempered Markov chain Monte Carlo (MCMC) \citep{choi2025bayesdag0}. Joint estimation across multiple graphs has been studied by jointGES, federated DAG-learning methods, and ZIO, which estimates dataset-specific DAGs from zero-inflated counts under a shared topological ordering \citep{wang2020jointdag,liu2025federatedbn,taskin2026zio}. These approaches address important parts of the problem, but differ from our target of scalable joint estimation of complete state DAGs and their deviations under a count model-based likelihood.

\subsection{Shared-structure models and continuous DAG learning}
In the undirected setting, Lee and Liu proposed a framework in which multiple precision matrices are jointly estimated by decomposing each condition-specific network into a common structure and an individual-specific component \citep{lee2015jointprecision}. Guo et al. likewise developed a method for the joint estimation of multiple graphical models that borrows strength across related conditions through shared structure \citep{guo2011jointgraphical}. Continuous DAG-learning methods such as NOTEARS and DAGMA make gradient-based structure learning computationally practical \citep{zheng2018notears,bello2022dagma}, but do not specify a multi-state count-data decomposition. Our earlier work, ZICO, used node-wise count likelihoods for a single DAG learning by continuous optimization \citep{sato2026dagcount}. The proposed framework combines these directions by coupling effective DAGs across states while retaining a negative-binomial observation model and explicit state-specific deviations.

\section{Problem setup}\label{sec:problem-setup}

Let $X^k\in\mathbb{Z}_{\geq0}^{n_k\times d}$ be the count matrix observed in state $k\in\{1,\ldots,s\}$, where \(s\) is the number of states, \(n_k\) is the number of observations in state \(k\), and \(d\) is the number of nodes, optionally with a sample-specific offset $o^k\in\mathbb{R}^{n_k}$. The learning target is a collection of weighted adjacency matrices $W^k\in\mathbb{R}^{d\times d}$, where $W^k_{ij}\neq0$ represents the directed edge $i\rightarrow j$. Each effective $W^k$ is constrained to be acyclic.

\subsection{Latent-backbone formulation}\label{sec:backbone}

Let \(W^{k} \in \mathbb{R}^{d \times d}\) be a directed weighted adjacency matrix for state \emph{k}, where \(d\) is the number of nodes, parameterized by a shared (backbone) component \(W_{0}\) and a state-specific deviation \(\Delta^{k}\). We model each state-specific directed network as \(W^{k} = W_{0} + \Delta^{k}\), where \(W_{0}\) captures shared structure, \(\Delta^{k}\) captures the deviations from the shared structure of each state, and \(W^{k}\) captures a sparse, state-specific matrix. We impose (i) sparsity on \(\Delta^{k}\), (ii) group regularization across states, and (iii) DAG constraints on \(W^{k}\). These regularization terms encourage a decomposition in which effects shared across states are represented in \(W_{0}\), and residual effects are represented in \(\Delta^{k}\).

\subsection{Reference-anchored formulation}\label{sec:reference}


We also consider the reference-anchored differential DAG learning. Let \(r\) denote the reference index. Instead of estimating an unsupervised backbone shared across all states, we anchor the decomposition to the reference DAG and formulate \(W^{k} = W^{r} + \Delta_{k}\) for \(k \neq r\).

This reference-centered coupling makes \(\Delta_{k}\) directly interpretable as changes in directed dependencies relative to the reference state. In contrast to the backbone formulation, which targets a shared core across all states, the reference-anchored approach is optimized for differential interpretation against a meaningful control.

\begin{figure}[t]
\centering
\includegraphics[width=0.90\textwidth]{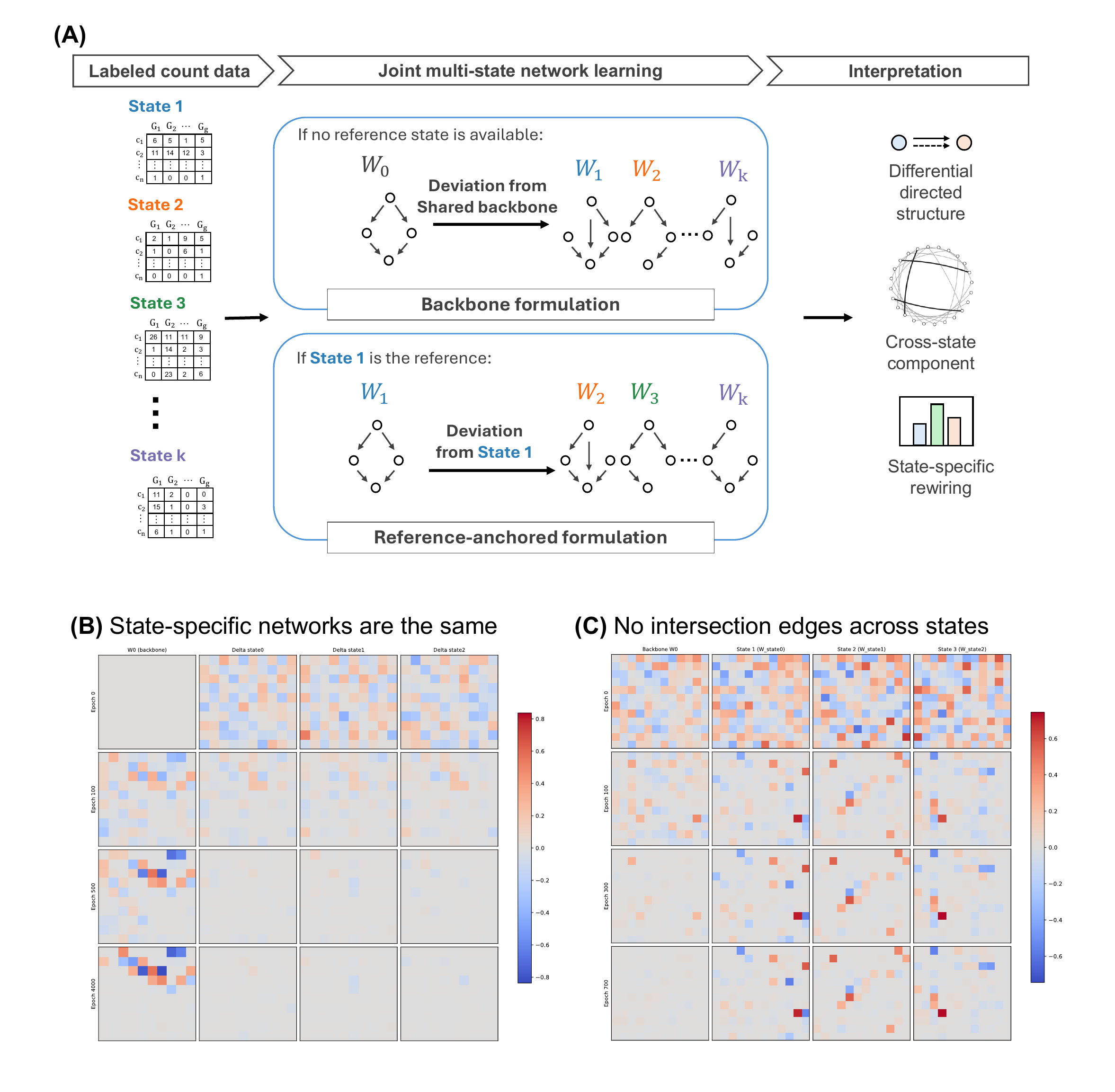}
\caption{Illustrative example of the proposed method. (A) Schematic overview. (B) $W_0$ is generated from a Barab\'asi--Albert random graph and three state-specific deviation matrices are zero. Starting from $W_0=0$, the model learns the shared component while the deviations approach zero. (C) $W_0$ is empty and the three state-specific deviations have no overlapping edges. The state matrices are recovered while the learned $W_0$ approaches zero.}\label{fig:overview}
\end{figure}

The conceptual illustration of the proposed method is shown in Fig.~\ref{fig:overview}A. We illustrate the learned decomposition in two three-state scenarios using the backbone formulation. (i) When all effective state-specific networks were identical and the selected penalty configuration favored allocation to the shared component, most common edge weights were assigned to \(W_{0}\), while the deviation matrices became close to zero (Fig.~\ref{fig:overview}B). On the other hand, (ii) if the state-specific relationships are completely different from each other with no intersection edges across states, the \(\Delta\) matrix grows to be the state-specific directed relationships, while the \(W_{0}\) matrix representing common backbone structures approaches zero (Fig.~\ref{fig:overview}C).

\section{Learning multi-state count DAGs}\label{sec:method}

\subsection{Backbone objective}\label{sec:objective}


We minimize the following objective:

\[
\begin{aligned}
\min\mathcal{J} ={}& \mu\Biggl[
\sum_{k = 1}^{s}\left( - l_{\text{NB}}\left( X^{k};W^{k},\alpha^{k},\theta^{k},o^{k} \right) \right) \\
&+ \lambda_{W_0}\left\| W_{0} \right\|_{1}
+ \lambda_{\text{state}}\sum_{k = 1}^{s}\left\| W^{k} \right\|_{1} \\
&+ \lambda_{\Delta}\sum_{k = 1}^{s}\left\| \Delta^{k} \right\|_{1}
+ \lambda_{\text{group}}\sum_{i \neq j}^{}\left\| \left( W_{ij}^{1},\ldots,W_{ij}^{s} \right) \right\|_{2}
\Biggr] \\
&+ \sum_{k = 1}^{s}{h\left( W^{k} \right)}
\end{aligned}
\]

The data-fit term \(l_{\text{NB}}\) is the average log-likelihood under a negative-binomial model with a log link, as introduced in the previous paper \citep{sato2026dagcount}. The vector \(\alpha^{k}\) contains state-specific intercept parameters for each variable, and \(\theta^{k}\) parameterizes its dispersion. An optional observation-specific offset \(o^k\) enters the log-mean. Here, \(\mu>0\) is the continuation multiplier applied to the likelihood and regularization terms.

To encourage acyclic graphs, we add a differentiable log-determinant penalty on the state-specific weighted adjacency matrix, \(h\left( W^{k} \right)\), as introduced in DAGMA \citep{bello2022dagma}. The $\ell_1$ penalties induce sparsity in the shared component \(W_{0}\), in each state graph \(W^{k}\), and in the deviations \(\Delta^{k}\), with the parameters \(\lambda_{W_0}\), \(\lambda_{\text{state}}\), and \(\lambda_{\Delta}\), respectively \citep{tibshirani1996lasso}. The group penalty promotes a shared sparsity pattern across states (edge-wise group lasso) with the parameter \(\lambda_{\text{group}}\).

To clarify how a fixed effective edge is divided between the shared backbone and the state-specific deviations, consider the edge \(i \to j\) with \(i \ne j\), and suppose its
coefficient \(b_k = W^k_{ij}\) is given in each state \(k\). We write \(b_k = c + \delta_k\), where \(c\) is the backbone coefficient and \(\delta_k\) is the deviation in state \(k\). For given values of \(b_k\), only the penalties on \(c\) and \(\delta_k\) determine how
the coefficients are split. Thus,

\[
c^\star \in \operatorname*{arg\,min}_{c\in\mathbb{R}}
\left\{
\lambda_{W_0}|c| + \lambda_\Delta \sum_{k=1}^s |b_k-c|
\right\},
\qquad
\delta_k^\star = b_k - c^\star.
\]

A solution \(c^\star\) is a weighted median of \(\{0,b_1,\ldots,b_s\}\), with weight \(\lambda_{W_0}\) on zero and weight \(\lambda_\Delta\) on each state coefficient. This follows from the subgradient condition

\[
0 \in \lambda_{W_0}\,\partial|c^\star|
  + \lambda_\Delta \sum_{k=1}^s \partial|c^\star-b_k|.
\]

Increasing \(\lambda_{W_0}\) relative to \(\lambda_\Delta\) puts more weight on zero and makes a zero backbone coefficient more likely. Increasing \(\lambda_\Delta\) relative to \(\lambda_{W_0}\)
gives more weight to the state coefficients. This conditional characterization concerns
 only the decomposition of fixed effective coefficients and it does not imply observational identifiability of the effective state matrices or uniqueness of the optimizer.

\subsection{Reference-anchored objective}\label{sec:reference-objective}

Let \(r \in \{1,\ldots,s\}\) denote a designated reference state. We define
\[
W^k = W^r + \Delta^k,\qquad k=1,\ldots,s,\qquad \Delta^r=0.
\]
The matrix \(W^r\) is estimated jointly with the other state graphs, and \(\Delta^k\) represents coefficient differences from the reference state.

Accordingly, the reference-anchored objective is obtained from the backbone objective by the substitutions

\[W_{0} \leftarrow W^{r}\text{ and}{\ \Delta}^{r} \leftarrow 0.\]

All negative-binomial likelihood and sparsity terms are otherwise unchanged. The edge-wise group penalty is instead evaluated over the effective graphs of the non-reference states only.

\subsection{Optimization}\label{sec:optimization}

All model parameters, including the shared matrix, state-specific deviations, intercepts, and dispersion parameters, were jointly optimized in PyTorch using AdamW \citep{loshchilov2019adamw}. At each iteration, we minimized the negative-binomial loss together with the sparsity and cross-state similarity, while imposing the log-determinant acyclicity penalty on each effective state-specific matrix. The continuation parameter multiplying the likelihood and regularization terms was initialized at 1 and multiplied by 0.2 every 500 iterations. Models were trained for a fixed number of iterations without early stopping. Random seeds were set for both NumPy and PyTorch \citep{paszke2019pytorch,harris2020numpy}. The displayed statistical objectives describe the likelihood and explicit structural penalties. The optimizer-level weight decay is not included in these expressions.

\section{\texorpdfstring{\rev{Model selection and binary graph reporting}}{Model selection and binary graph reporting}}\label{sec:model-selection}

\subsection{Stability-guided regularization selection}\label{sec:stars}

For the reference-anchored formulation, we recommend a two-stage procedure that does not use ground-truth edges. We use a procedure inspired by the stability approach to regularization selection (StARS) \citep{liu2010stars}. Under the substitution \(W_{0} \leftarrow W^{r}\) defined above, the existing penalty \(\lambda_{W_0}\) acts on the reference graph \(W^{r}\). Candidate pairs of the reference penalty \(\lambda_{W_0}\) and deviation penalty \(\lambda_{\Delta}\) are fitted to repeated within-state subsamples, and the remaining observations are scored by mean held-out negative-binomial log-likelihood. For each \(\lambda_{W_0}\), we record the best held-out likelihood across the candidate \(\lambda_{\Delta}\) values and select the \(\lambda_{W_0}\) with the largest value. Conditional on that \(\lambda_{W_0}\), deviation-edge selection frequencies \(\pi_e\) are calculated across subsample refits at each \(\lambda_{\Delta}\) using a prespecified absolute-coefficient threshold. Instability is summarized as the mean of \(2\pi_e(1-\pi_e)\) across off-diagonal deviation edges and non-reference states. We select the smallest \(\lambda_{\Delta}\) whose instability does not exceed a prespecified threshold \(\beta\). If no candidate satisfies \(\beta\), we select the \(\lambda_{\Delta}\) with minimum instability. The selected model is then refitted to all observations.

The simulation analysis used 15 stratified subsamples containing 80\% of observations per state, an instability threshold of \(\beta=0.03\), and candidate grids of \(\lambda_{W_0}\in\{0.03,0.05,0.08\}\) and \(\lambda_{\Delta}\in\{0.10,0.20,0.30\}\).

\subsection{\texorpdfstring{\rev{Bootstrap consensus}}{Bootstrap consensus}}\label{sec:bootstrap}

For binary selection, we compared a single-fit fixed-threshold procedure with ordinary bootstrap consensus. For the fixed-threshold procedure, edges with an absolute estimated coefficient greater than 0.1 were retained. For bootstrap consensus, observations were resampled with replacement within each state, the model was refitted to each of the bootstrap samples, and an edge was counted as selected in a refit when its absolute coefficient exceeded 0.1. Edges with a selection frequency of at least 0.8 were retained in the consensus graph. State-specific selections from both procedures were greedily projected to DAGs before evaluation, whereas differential-edge matrices were evaluated without DAG projection. Wall-clock runtime was recorded for both the single full-data fit and the complete bootstrap analysis.

{\color{revisionred}Thus, subsampling selects the regularization parameters. Bootstrap consensus then filters reported edges with those parameters fixed. Neither procedure provides formal false-discovery-rate control.}


\section{Experimental evaluation}\label{sec:experiments}

The datasets and evaluation criteria used in each experiment are described below.

\subsection{Simulation design}\label{sec:simulation-design}

In the simulation sections and figures, \(p\) denotes the number of nodes and \(K\) denotes the number of states. We generated 100 observations per state in the benchmark simulations. In the baseline-derived simulations, we generated a reference DAG with a specified number of edges and signed edge weights. We generated each non-reference DAG independently from the reference DAG by adding or removing edges while preserving acyclicity and changing the weights of a subset of retained edges. For each state, we sampled node-specific
zero-inflation, scale, and dispersion parameters and generated zero-inflated counts from the resulting model. For the symmetric four-state design, we added edges independently to the same shared DAG for each state and generated negative-binomial observations per state without
zero inflation.

Throughout the manuscript, the fitted observation model was negative-binomial without an explicit zero-inflation component. We introduced zero inflation in the baseline-derived simulations to evaluate robustness to observation-model misspecification.

\subsection{Baselines}\label{sec:baselines}

Subsequently, we compared our proposed methods with the differential causal structure learning algorithms. BayesDAG0, a Bayesian approach for two-sample causal discovery from observational zero-inflated count data, models each condition using zero-inflated negative-binomial DAGs and performs posterior inference via parallel-tempered MCMC. Using the publicly available R implementation, we obtained edge-wise posterior inclusion probabilities by averaging MCMC samples of the binary adjacency indicators from the chains, which provided continuous edge scores for ranking-based evaluation. When a single point estimate of the network was required, we thresholded the posterior inclusion probabilities at 0.5. We then assessed performance under the same evaluation protocol as the proposed method, reporting accuracy for both within-condition edge recovery and between-condition differential structure detection. We also compared the proposed method with DCI, a method for estimating structural differences between two causal graphs from observational data. Using the publicly available Python implementation with stability selection, we obtained edge-wise selection frequencies as continuous scores for ranking-based evaluation of differential edges. Because DCI is designed to estimate only the differential graph rather than full condition-specific networks, it was evaluated only for between-condition differential structure detection, \(\Delta_{k}\). As a multi-state Gaussian-DAG baseline, we additionally evaluated jointGES, which jointly estimates condition-specific DAGs while encouraging structural similarity across states. Because jointGES assumes continuous approximately Gaussian observations, count matrices were transformed using log(x+1). The resulting condition-specific adjacency matrices were evaluated for state-specific graph recovery. Differential edges were defined by differences between the estimated condition-specific adjacency matrices and the designated reference-state adjacency matrix.

We further considered two ablation baselines implemented using the same negative-binomial DAG-learning architecture as the proposed method. In the independent-fitting baseline, a separate single-state DAG was fitted to each condition without parameter sharing or cross-state regularization. This baseline evaluates whether joint estimation improves recovery by borrowing information across related states. Condition-specific graphs were evaluated directly, and differential graphs were obtained by comparing each fitted state-specific adjacency matrix with the independently fitted reference-state matrix.

In the shared-only, pooled baseline, all states were constrained to share a single adjacency matrix. This model therefore tests whether complete sharing of one DAG across all states is sufficient, in contrast to the partial-sharing assumption of the proposed framework. The common adjacency matrix was evaluated against each true state-specific graph and was not evaluated for differential-edge recovery because it contains no state-specific deviation component.


\subsection{Evaluation metrics}\label{sec:metrics}

We evaluated continuous edge-ranking performance using the area under the precision--recall curve (AUPRC), which is well suited to sparse graphs. Binary edge recovery was summarized using precision, true positive rate (TPR; recall), FDR, and F1 score for reference-graph, state-graph, and differential-edge recovery. For differential-edge recovery, absolute differences between the estimated condition-specific and reference coefficients were ranked against the generating symmetric-difference graph, which contained edges present in only one of the two states. This endpoint therefore measures changes in edge presence or absence rather than weight-only changes on edges present in both states. Results were aggregated across simulation seeds and reported as mean and standard deviation. For evaluation, each estimated state-specific graph was compared with its corresponding generating adjacency matrix, whereas both the backbone component and the reference graph in the reference-anchored formulation were evaluated against the generating baseline adjacency matrix.

To complement edge-wise evaluation, we assessed global graph discrepancy using structural Hamming distance (SHD) and structural intervention distance (SID) using the same single-fit and bootstrap consensus networks. SHD was evaluated for network sizes up to \(p=500\), whereas SID was evaluated up to \(p=100\) using the R package bnlearn \citep{scutari2010bnlearn,peters_structural_2015}.

\subsection{Implementation and statistical analysis}\label{sec:implementation}


Model fitting and numerical analyses were performed in Python, and figures were prepared using Python and R.

\section{Results}\label{sec:results}

\subsection{Recovery of shared and state-specific structure}\label{sec:recovery}

{\color{revisionred}
We generated multi-state count data from DAGs with controlled network size, sample size, density, structural changes, and shared-edge weight shifts. We evaluated recovery of the reference or backbone, each effective state DAG, and differential edges, together with wall-clock runtime.
}

{\color{revisionred}
In baseline-derived simulations with four, six, and eight states and p = 10--100 nodes, the reference-anchored formulation more accurately recovered the generating reference DAG, whereas both formulations achieved similar AUPRC for effective state DAGs. Fig.~\ref{fig:simulation}A shows threshold-free ranking performance. Binary graph recovery was evaluated separately using bootstrap consensus analysis at fixed regularization parameters. After retaining edges selected in at least 80\% of ten bootstrap refits and projecting state networks to DAGs, empirical state-graph FDR was 0.137--0.228 at p = 10--20 and 0.033--0.060 at p = 50--100, with TPR of 0.730--0.873. The reference-anchored formulation generally yielded higher F1 scores for recovery of the generating reference graph, whereas differential edges remained more difficult to recover than effective state graphs.
}

In a symmetric four-state setting without a privileged reference, the backbone formulation had the highest mean AUPRC for the generating shared component across the evaluated network sizes (Fig.~\ref{fig:simulation}B). This supports using the backbone model when the target is a cross-state component rather than changes from a designated control.


\subsection{\texorpdfstring{\rev{Comparative accuracy and computational scaling}}{Comparative accuracy and computational scaling}}\label{sec:scaling}

\begin{figure}[t]
\centering
\includegraphics[width=0.94\textwidth]{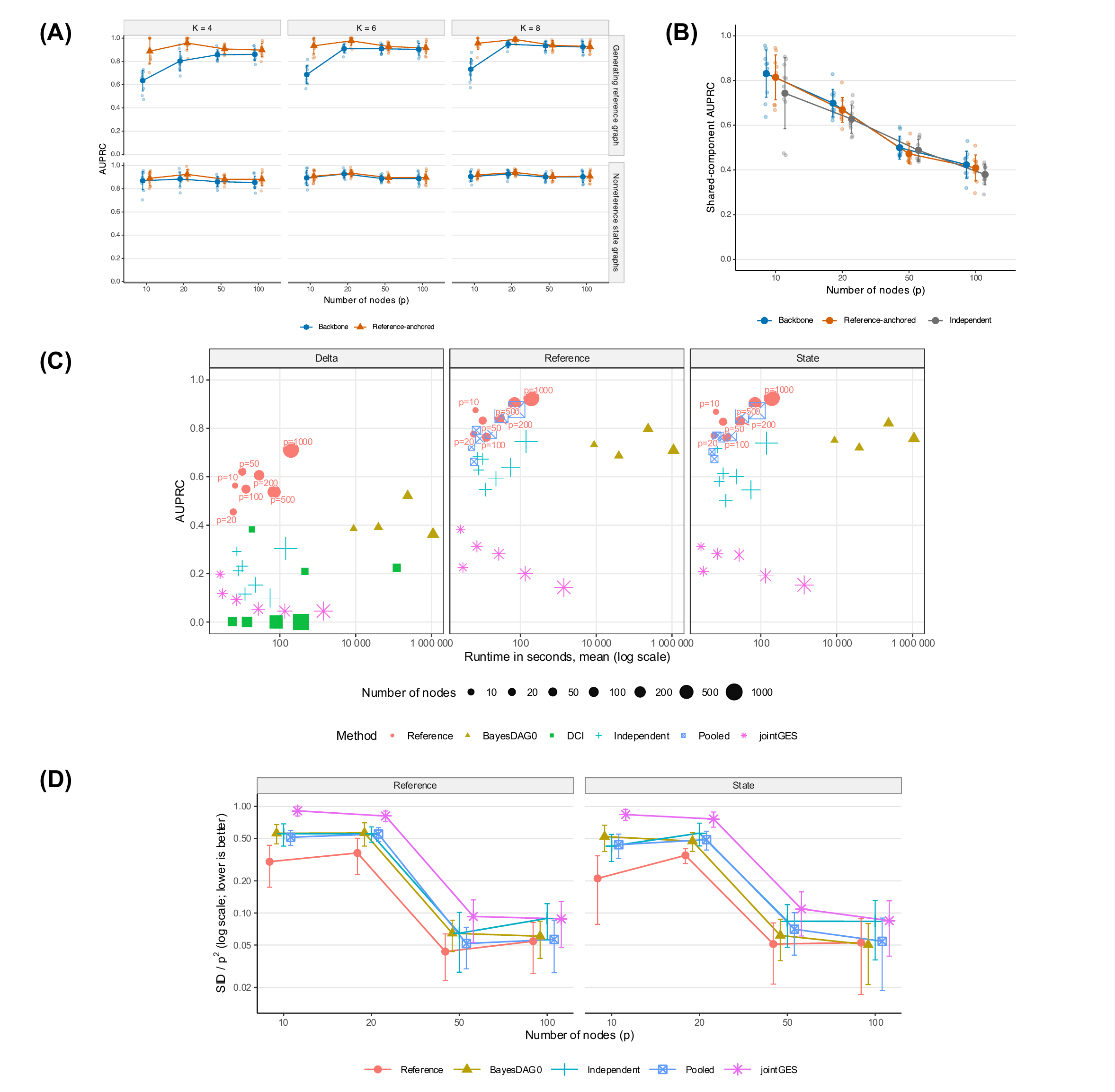}
\caption{\rev{Simulation-based evaluation of cross-state, state-specific, and differential DAG recovery. (A) Recovery of reference and effective state DAGs in baseline-derived simulations with four, six, or eight states and $p=10,20,50,$ or $100$. AUPRC uses continuous edge scores and  bootstrap binary metrics are reported separately. (B) Recovery of the shared component in symmetric reference-free simulations. (C) AUPRC versus mean single-fit runtime. Bootstrap refitting is excluded. DCI is shown only for differential-edge recovery. For \(p \geq 100\), DCI selected no edges because the subsamples were too small for its screening test. (D) Structural intervention distance divided by $p^2$ for reference and effective non-reference DAGs in two-state simulations. Points and error bars show means and standard deviations.}}\label{fig:simulation}
\end{figure}

The reference-anchored formulation jointly estimates a reference network and deviations for multiple non-reference states, whereas several comparator methods are restricted to two-condition analyses. To enable a common benchmark, we compared the proposed formulation with BayesDAG0, DCI, jointGES, independently fitted DAGs, and a shared-only pooled model in two-state simulations with up to \(p = 1000\) nodes. Fig.~\ref{fig:simulation}C summarizes the trade-off between edge-recovery accuracy and computational runtime for the reference graph, state-specific graphs, and differential edges.

The proposed method maintained strong AUPRC for reference- and state-specific graph recovery while remaining computationally tractable as network size increased. BayesDAG0 achieved competitive accuracy in several smaller settings but required substantially longer runtimes and was evaluated only through p = 100. Independent fitting generally showed lower recovery than the proposed joint model, whereas the shared-only pooled model recovered common structure but cannot represent between-state differences by construction. jointGES showed lower recovery under the non-Gaussian count-data setting, and DCI was evaluated only for differential-edge recovery because it does not estimate complete condition-specific graphs.


As a graph-level evaluation of the inferred DAGs beyond edge-wise recovery, SHD and SID analyses showed that the reference-anchored model remained competitive in structural recovery and generally favorable in intervention-distance performance for the single-fit setting (Fig.~\ref{fig:simulation}D).

Importantly, we observed a substantial difference in computational cost between the proposed approach and the other approaches. BayesDAG0 required a longer runtime because it relies on separate one-sample and two-sample MCMC procedures, whereas the proposed method could be fit much more efficiently with gradient-based optimization (Fig.~\ref{fig:simulation}C). This computational gap is practically important because it affects how easily the methods can be applied and tuned in realistic analyses. The lower runtime of the proposed method also made it feasible to explore multiple regularization settings and adapt the model to different sparsity regimes, and perform bootstrapping analyses, which was particularly useful in the sparser settings.

\subsection{\texorpdfstring{\rev{Practical regularization and binary edge selection}}{Practical regularization and binary edge selection}}\label{sec:selection-results}

{\color{revisionred}
Differential-edge recovery was sensitive to the sparsity of rewiring, motivating an evaluation of practical model selection without access to the generating graph. We applied the two-stage StARS-inspired procedure described above to ten sparse \(p=100\) replicates. Held-out negative-binomial likelihood selected \(\lambda_{W_0}=0.08\) in all ten replicates, and the instability criterion selected \(\lambda_{\Delta}=0.10\) in eight replicates and 0.20 in two. Full-data refits had mean AUPRC of \(0.771 \pm 0.073\) for the reference graph, \(0.772 \pm 0.078\) for state graphs, and \(0.560 \pm 0.193\) for differential-edge ranking. Thus, the procedure provided a ground-truth-free route to regularization selection that retained mean AUPRCs above 0.77 for both reference- and state-graph recovery, although differential-edge ranking was less accurate and more variable. However, it does not establish globally optimal penalties or formal error control.
}

{\color{revisionred}
The bootstrap consensus analysis served a distinct purpose: it filtered the final binary graph by requiring reproducible selection across resampled datasets after the regularization parameters had been fixed. Across the four-, six-, and eight-state simulations and the two-state comparison, this filtering generally improved precision and reduced empirical FDR, with a corresponding loss of recall. Bootstrap consensus should therefore be interpreted as a reproducibility-oriented binary summary, not as a replacement for threshold-free AUPRC or intervention-based evaluation.
}

\section{Discussion}\label{sec:discussion}

We developed a multi-state framework that separates cross-state structure from context-specific rewiring in directed graphical models. It combines a negative-binomial likelihood for overdispersed counts, differentiable acyclicity control, and cross-state coupling \citep{zheng2018notears,bello2022dagma}. The backbone and reference-anchored formulations estimate effective state-specific DAGs together with either a latent shared component or baseline-relative changes. \rev{Across simulations, sharing information across related states improved graph recovery while retaining state-specific structure.}

Despite these advantages, several limitations should be noted. First, identifiability of multi-state decompositions is not guaranteed from observational data alone: while the state-specific graphs \(W^{k}\) may be well supported by the likelihood, the allocation of edges into a shared component (e.g., \(W_{0}\) in the backbone setting) versus state-specific deviations (e.g., \(\Delta^{k}\)) can depend on modeling choices and regularization strengths. Second, our current formulation relies on a parametric node-wise likelihood and link functions. Although the utilization of negative-binomial models improves fidelity for count data, misspecification, such as unmodeled technical effects, compositionality, batch effects, or nonlinear relationships, can bias both structure and differential edges \citep{hafemeister2019sctransform,leek2010batch}. Third, while continuous optimization enables scalability, performance can be sensitive to hyperparameters and may exhibit local-minima behavior, motivating robust model-selection procedures and stability analyses.



Importantly, the proposed decomposition framework is not limited to unordered categorical state labels. For ordered categorical data, such as disease stages, developmental trajectories, time-course experiments, or ordinal clinical phenotypes, our implementation supports a fused-penalty formulation that constrains adjacent conditions to have similar state-specific components \citep{danaher2014jgl}. This design enables the model to borrow information across neighboring states, while preserving the ability to detect condition-specific changes. Therefore, beyond the analyses presented here, the framework provides a natural extension to ordered states, where networks are expected to evolve progressively rather than change independently across conditions. Also, our framework is not limited to negative-binomial models. Any regression-like model with a tractable likelihood or surrogate, such as spline or kernel regression, could be used to accommodate a broader range of data distributions, albeit at greater computational cost.

\section{Conclusion}\label{sec:conclusion}

We presented a method for jointly estimating state-specific DAGs from count data using either a reference graph or a latent backbone. In the simulations, joint estimation generally improved recovery relative to independent fitting.

\backmatter

\section*{\texorpdfstring{\rev{Statements and Declarations}}{Statements and Declarations}}




\subsection*{Data and code availability}


The source code and analysis scripts are available from GitHub (\url{https://github.com/noriakis/deltabn}). The repository includes installation instructions and a tutorial notebook demonstrating model fitting, sequencing-depth offset handling, bootstrap analysis, and stability-guided regularization selection.

\subsection*{Competing interests}

The authors declare that they have no competing interests.

\subsection*{Funding}

This work was supported in part by JSPS KAKENHI Grant Numbers 25K21331 and 25K22560 and by a grant from the Takeda Science Foundation to N.S. The funders had no role in the study design, data analysis, interpretation of the results, or preparation of the manuscript.

\subsection*{Authors' contributions}

N.S. conceived the study, developed the methodology and software, performed the analyses, and prepared the figures. N.S. wrote the original manuscript. M.S., S.K., R.Y., and S.I. contributed to the interpretation of the results and critical revision of the manuscript. S.I. supervised the study. All authors reviewed and approved the final manuscript.

\subsection*{Acknowledgements}

Not applicable.

\bibliography{references_fixed}

\end{document}